\documentclass[conference]{IEEEtran}
\IEEEoverridecommandlockouts
\usepackage{cite}
\usepackage{amsmath,amssymb}
\usepackage{graphicx}
\usepackage{booktabs}
\usepackage{xcolor}
\usepackage{textcomp}
\usepackage[hyphens]{url}
\usepackage[caption=false,font=footnotesize]{subfig}
\usepackage{tikz}
\usetikzlibrary{arrows.meta,positioning}

\begin{document}

\title{GeoCell: Cell Counting with Per-Cell Reliability from a Single Offset Field}

\author{
\IEEEauthorblockN{Narges Yarahmadi Gharaei\IEEEauthorrefmark{1},
Darshana Upadhyay\IEEEauthorrefmark{1},
Ali\'enor J. Jamet\IEEEauthorrefmark{2},
Delaney C. M. Henderson\IEEEauthorrefmark{2},\\
Michele L. Hooper\IEEEauthorrefmark{2},
Balwantray C. Chauhan\IEEEauthorrefmark{2}\IEEEauthorrefmark{3},
Srinivas Sampalli\IEEEauthorrefmark{1}}
\IEEEauthorblockA{\IEEEauthorrefmark{1}Faculty of Computer Science, Dalhousie University, Halifax, Canada\\
\IEEEauthorrefmark{2}Department of Ophthalmology and Visual Sciences, Dalhousie University, Halifax, Canada\\
\IEEEauthorrefmark{3}Department of Ophthalmology, Nova Scotia Health, Halifax, Canada\\
narges.yarahmadi@dal.ca}
}

\maketitle

\begin{abstract}
Automated cell counting reports totals and locations but rarely says which detections can be trusted. We present GeoCell, which learns one two-channel offset field from approximate point annotations, decodes cell locations and the count from where the vectors converge, and reads a reliability score for every detected cell from the geometry of the same field. It needs no second network, ensemble, or repeated forward pass: a small logistic model, fitted on validation data, maps vote convergence and basin shape to the probability that a detection matches a reference annotation. On 120 retinal ganglion cell (RGC) images from five unseen mice, GeoCell reaches a counting error of 6.09\% and localization F1 of 0.888. The field-based score identifies unmatched detections with an Area Under the Receiver Operating Characteristic (AUROC) of 0.818, compared with 0.764 for vote-peak height and 0.791 for eight-pass test-time augmentation, which takes about four times as long per image. The score is also well calibrated (expected calibration error 0.009), and among the 2\% most doubtful detections, 72\% are unmatched, against 28\% when ranked by peak height. Used as the detection filter, it raises F1 from 0.888 to 0.916 at a similar observed counting error. In a separate mask-assisted model for DSB2018 nuclei, the same features reach an AUROC of 0.918, versus 0.719 for peak height and 0.866 for eight-pass test-time augmentation. One forward pass therefore yields the count, a location for every counted cell, and an indication of which cells merit review.
\end{abstract}


\section{Introduction}
Glaucoma affects more than 80 million people worldwide and is projected to affect over 110 million by 2040 \cite{quigley1996number,tham2014global}. Its defining pathology is the progressive loss of retinal ganglion cells (RGCs), which can precede measurable visual-field defects \cite{medeiros2013retinal}. In experimental glaucoma and neuroprotection studies, RGC density in immunolabeled whole-mount retinas is therefore a primary outcome. Manual counting of thousands of cells per retina is labor-intensive and observer-dependent, and automated tools must cope with crowding in the central retina, sparse fields in the periphery, uneven staining, background fluorescence, and vessel occlusion.

Density-regression methods learn from point annotations and obtain counts by integrating a density map \cite{lempitsky2010learning,xie2018microscopy}; segmentation methods predict masks or flow fields and count the reconstructed instances \cite{schmidt2018stardist,graham2019hovernet,stringer2021cellpose,cutler2022omnipose}, but require pixel-level masks that are rarely available for RGC data. In practice, laboratories annotate one click per cell, often off center. Whichever method is used, a user receives hundreds of detections per image with little indication of which ones to doubt, and checking all of them defeats the purpose of automation.

We observe that an offset field, in which every pixel of a cell points to its center, carries more evidence about each detection than the height of a peak. Many pixels vote independently. Whether their votes agree, whether their vectors point straight at the center, and whether they come from a complete, symmetric disc are all measurable without any further computation by the network. We therefore train a single field from approximate clicks and use it for three outputs: the count, the cell locations, and a per-cell reliability.

\textbf{Contributions.} (i) GeoCell, a point-supervised two-channel offset field from which counts and locations are decoded by geometric voting with a crowding-aware basin filter; (ii) a per-cell reliability score read from the geometry of that field, with no additional head, network, or forward pass; (iii) an evaluation on five unseen mice and on the 2018 Data Science Bowl dataset (DSB2018) nuclei showing how well the score finds unmatched detections, how well it is calibrated, how it compares with test-time augmentation, how much review effort it saves, how it performs as a filter, and which geometric cues carry the signal.

\section{Related Work}
\textit{Point-supervised counting.} Density-map and local-count regression \cite{lempitsky2010learning,xie2018microscopy,zheng2024rethinking} count efficiently from dot annotations, but locations depend on post-processing. RGC-specific tools have followed this route or used detection networks \cite{gharaei2024comparative,gharaei2026hybrid,masin2021rgcode,ma2023rgcnet,yang2025mstayolo}.

\textit{Vector fields.} HoVer-Net \cite{graham2019hovernet}, Cellpose \cite{stringer2021cellpose,pachitariu2022cellpose2,pachitariu2025cpsam}, and Omnipose \cite{cutler2022omnipose} regress fields derived from instance masks and combine them with foreground branches to reconstruct masks. Center-offset embeddings \cite{neven2019instance} and Mudslide \cite{wang2024mudslide} also group pixels by where they point. GeoCell is count-first: its field is supervised from clicks, and counts and locations are read directly from vote convergence.

\textit{Knowing which outputs to trust.} Cellpose discards masks whose predicted flow disagrees with the flow recomputed from the mask \cite{stringer2021cellpose}, StarDist predicts an object probability used for suppression \cite{schmidt2018stardist}, and Mask Scoring Region-based Convolutional Neural Network (R-CNN) adds a head that predicts mask quality \cite{huang2019maskscoring}. General uncertainty estimators such as Monte Carlo dropout \cite{gal2016dropout} and deep ensembles \cite{lakshminarayanan2017ensembles}, like test-time augmentation \cite{wang2019aleatoric}, need repeated passes or several models. Closest to our goal, Gomariz et al. \cite{gomariz2022probabilistic} assign calibrated probabilities to cell proposals from a Bayesian density-regression network and a random-forest classifier. GeoCell instead reads the evidence already present in one deterministic offset field of a point-supervised model and adds nothing to the network.

\section{Method}
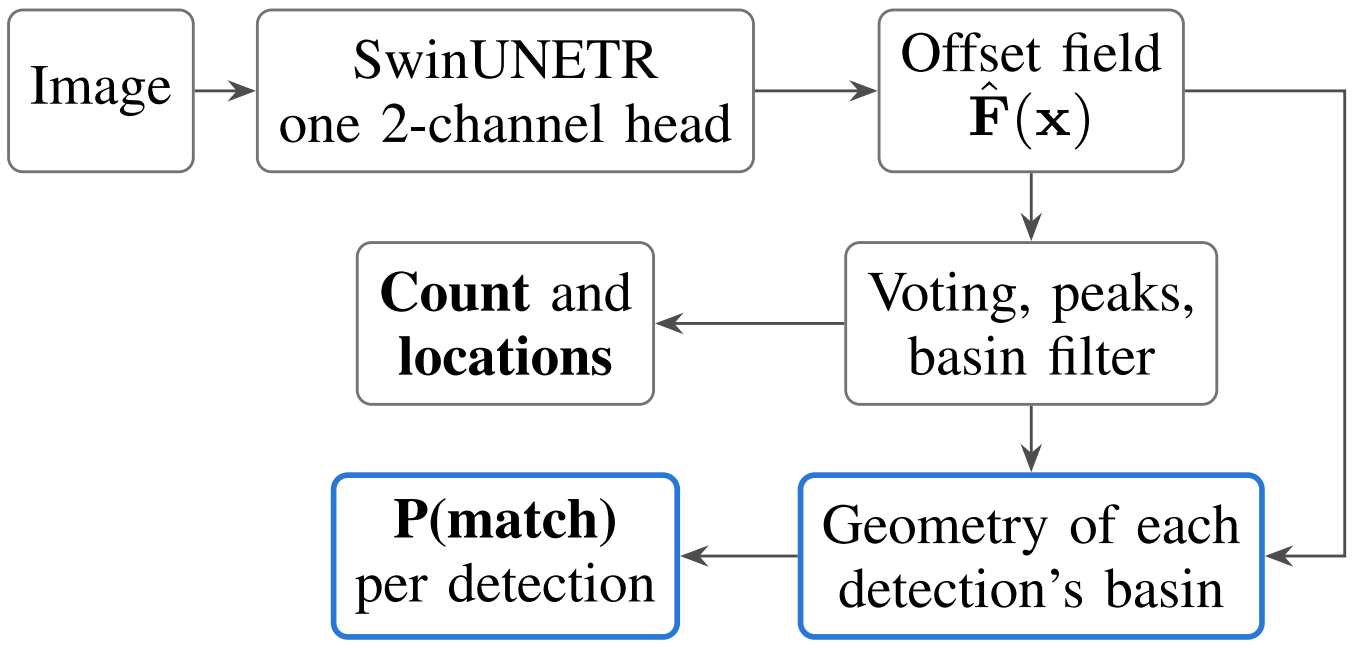
\begin{figure}[t]
\centering
\resizebox{\columnwidth}{!}{%
\begin{tikzpicture}[
  font=\footnotesize,
  box/.style={
    draw=black!55,
    rounded corners=2pt,
    align=center,
    minimum height=8mm,
    inner sep=3pt
  },
  ours/.style={
    box,
    draw={rgb,255:red,42;green,120;blue,214},
    line width=0.8pt
  },
  arr/.style={
    -{Stealth[length=4pt]},
    draw=black!70
  }
]
\node[box] (img) at (0,0) {Image};
\node[box] (net) at (2,0)
  {SwinUNETR\\one 2-channel head};
\node[box] (field) at (4.6,0)
  {Offset field\\$\hat{\mathbf{F}}(\mathbf{x})$};

\node[box] (vote) at (4.6,-1.15)
  {Voting, peaks,\\basin filter};
\node[box] (out) at (2,-1.15)
  {\textbf{Count} and\\\textbf{locations}};

\node[ours] (feat) at (4.6,-2.3)
  {Geometry of each\\detection's basin};
\node[ours] (rel) at (2,-2.3)
  {\textbf{P(match)}\\per detection};

\draw[arr] (img) -- (net);
\draw[arr] (net) -- (field);
\draw[arr] (field) -- (vote);
\draw[arr] (vote) -- (out);
\draw[arr] (vote) -- (feat);
\draw[arr] (feat) -- (rel);

\draw[arr] (field.east) -- (6.15,0)
  |- (feat.east);
\end{tikzpicture}%
}
\caption{GeoCell inference. A single predicted field gives the
count and locations by geometric voting; the pixels that voted
for each detection are then used again to estimate how reliable
it is.}
\label{fig:pipeline}
\end{figure}

Fig.~\ref{fig:pipeline} illustrates the GeoCell inference pipeline, in which a single predicted offset field is used to estimate cell counts and locations through geometric voting. The spatial geometry of the resulting detection basins is subsequently analysed to estimate the reliability of individual detections.

\subsection{Point-Directed Offset Targets}
\begin{figure}[t]
\centering
\subfloat[Input tile]{\includegraphics[width=0.30\columnwidth]{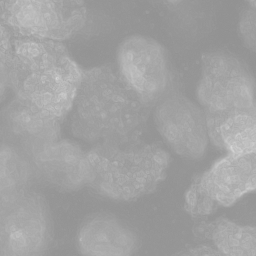}}\hfill
\subfloat[Target field $\mathbf{F}^{*}$]{\includegraphics[width=0.30\columnwidth]{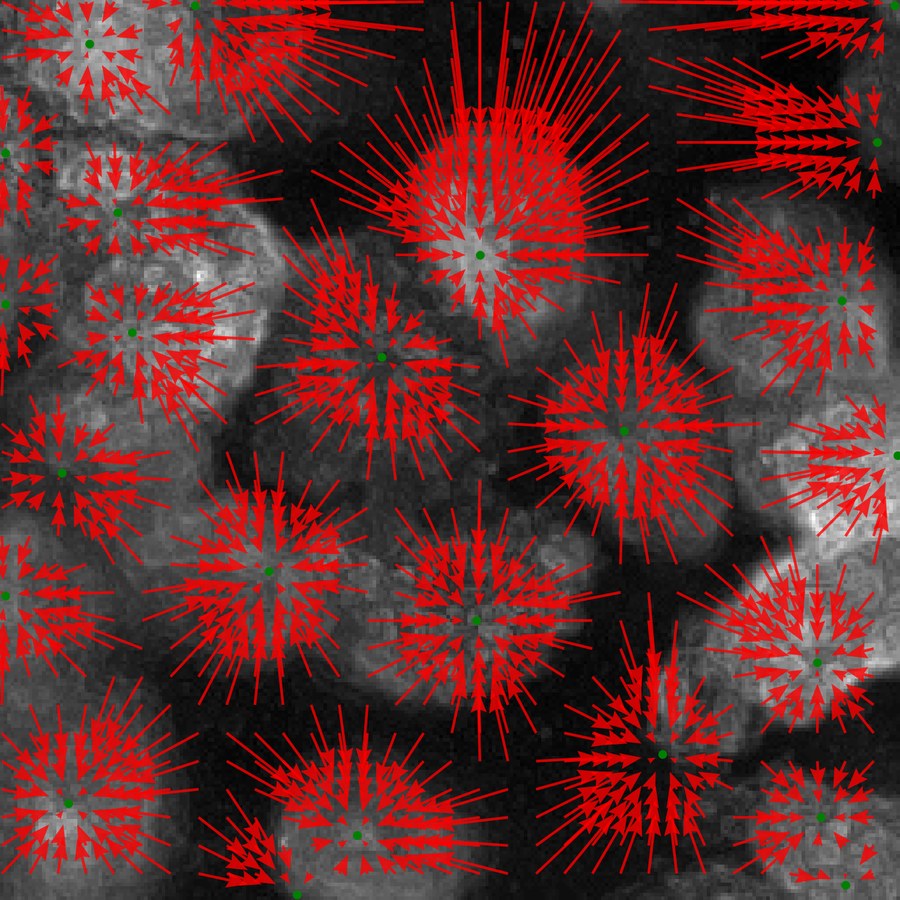}}\hfill
\subfloat[Predicted field $\hat{\mathbf{F}}$]{\includegraphics[width=0.30\columnwidth]{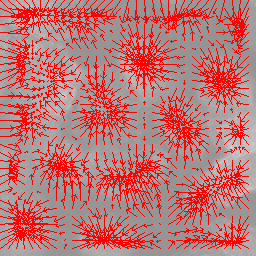}}
\caption{A $256\times256$ RGC tile. (a) DIC-like network input; (b) training target built from approximate clicks, drawn on the fluorescence image; (c) predicted field, in which neighboring groups of vectors converge on distinct cells.}
\label{fig:tile}
\end{figure}

Let $\mathcal{P}=\{\mathbf{p}_1,\ldots,\mathbf{p}_N\}$ be the annotated points of an image, which need not coincide with cell centers. Given a coarse cell scale $s$, each point defines a training support $\mathcal{S}_i=\{\mathbf{x}:\|\mathbf{x}-\mathbf{p}_i\|_2\le s\}$. Pixels in the union of supports are assigned to their nearest point $\mathbf{p}_{\psi(\mathbf{x})}$, and the target field is
\begin{equation}
\mathbf{F}^{*}(\mathbf{x})=\begin{cases}\mathbf{p}_{\psi(\mathbf{x})}-\mathbf{x}, & \mathbf{x}\in\bigcup_i\mathcal{S}_i,\\ \mathbf{0}, & \text{otherwise.}\end{cases}
\label{eq:target}
\end{equation}
The supports only define where supervision applies; they are never network inputs. For RGCs we use $s=25$ pixels (5.7~$\mu$m), set from the 7--20~$\mu$m soma range. Fig.~\ref{fig:tile} shows a target and the field learned from it.

\subsection{Network and Training}
A 2-D SwinUNETR \cite{hatamizadeh2021swin} (feature size 48) is followed by a residual refinement block and one two-channel head with output $\hat{\mathbf{F}}=50\tanh(\cdot)$ (25.2M parameters). The core loss supervises the field inside the supports and keeps the background still,
\begin{equation}
\mathcal{L}_{\mathrm{core}}=\mathcal{L}_{\mathrm{off}}+2\mathcal{L}_{\mathrm{fix}}+\mathcal{L}_{\mathrm{mag}}+0.5\mathcal{L}_{\mathrm{bg}},
\label{eq:core}
\end{equation}
where $\mathcal{L}_{\mathrm{off}}$ is a Smooth-$\ell_1$ loss to $\mathbf{F}^{*}$, $\mathcal{L}_{\mathrm{fix}}$ up-weights pixels near the points, where convergence is decided, $\mathcal{L}_{\mathrm{mag}}$ matches magnitudes, and $\mathcal{L}_{\mathrm{bg}}$ suppresses background offsets. A refinement stage adds regularizers on the voting behavior,
\begin{equation}
\mathcal{L}=\mathcal{L}_{\mathrm{core}}+0.25\mathcal{L}_{\mathrm{hard}}+0.15\mathcal{L}^{+}_{\mathrm{sink}}+0.20\mathcal{L}^{-}_{\mathrm{sink}}+0.10\mathcal{L}_{\mathrm{ov}}.
\label{eq:total}
\end{equation}
$\mathcal{L}_{\mathrm{hard}}$ penalizes the largest 2\% of background magnitudes; $\mathcal{L}^{+}_{\mathrm{sink}}$ requires a strong vote within 8 pixels of each target convergence point in a differentiable vote map, tolerating displaced clicks; $\mathcal{L}^{-}_{\mathrm{sink}}$ penalizes strong votes elsewhere; and $\mathcal{L}_{\mathrm{ov}}$ enforces agreement between overlapping tiles.

\subsection{Voting and Basin Filtering}
Images are processed as overlapping $256\times256$ tiles whose fields are blended with distance-to-edge weights. A pixel votes at $\mathbf{d}(\mathbf{x})=\mathbf{x}+\hat{\mathbf{F}}(\mathbf{x})$ if $\|\hat{\mathbf{F}}(\mathbf{x})\|_2>0.5$ and below 0.95 of its maximum and it passes a directional-coherence check. Local maxima of the smoothed vote map ($\sigma=3$) above the mean by 4 standard deviations and at least 7 pixels apart become candidates, and candidates closer than 30 pixels are merged.

For candidate $\hat{\mathbf{c}}_i$, let $\rho_i$ be the 90th percentile of offset magnitudes over the pixels voting within 5 pixels of it, $R$ the 75th percentile of positive $\rho_i$ in the image, and $q=d_{\mathrm{NN}}/(2R+\epsilon)$ a spacing ratio built from the median nearest-neighbor distance $d_{\mathrm{NN}}$. The crowding-aware filter keeps candidate $i$ if
\begin{equation}
\rho_i\ge 0.9R\max\{0.6,\;1-2[1-q/q_0]_+\},\qquad q_0=1.4447,
\label{eq:filter}
\end{equation}
so small basins are removed in sparse images but tolerated in crowded ones. All decoder constants were set on validation data.

\subsection{Per-Cell Reliability from the Same Field}
\label{sec:rel}
For every candidate, \emph{before} filtering, we collect its basin $\mathcal{B}_i$: the pixels with a usable offset whose destination is nearest to $\hat{\mathbf{c}}_i$ and within $t$ pixels of it ($t=8$ for RGCs); $\rho_i$ now denotes the 90th percentile of offset magnitudes over $\mathcal{B}_i$. From $\mathcal{B}_i$ and the vote map we compute eleven quantities in four groups.

\textit{Convergence:} the number of voting pixels; their mean destination error $\mathrm{E}_{\mathbf{x}\in\mathcal{B}_i}\|\mathbf{d}(\mathbf{x})-\hat{\mathbf{c}}_i\|_2$; and the fraction landing within 2 pixels.

\textit{Shape:} straightness, the mean cosine between $\hat{\mathbf{F}}(\mathbf{x})$ and $\hat{\mathbf{c}}_i-\mathbf{x}$ over pixels farther than 3 pixels from $\hat{\mathbf{c}}_i$; fill, $|\mathcal{B}_i|/(\pi\rho_i^2)$; asymmetry, $\|\mathrm{E}_{\mathbf{x}}[\hat{\mathbf{c}}_i-\mathbf{x}]\|_2/\rho_i$; and the Jacobian residual, the median norm $\|\partial\mathbf{d}/\partial\mathbf{x}\|_F$, which is zero for an ideal field that maps a whole cell to one point.

\textit{Peak, size, and spacing:} vote-peak height, basin radius $\rho_i$, and distance to the nearest detection.

\textit{Position:} distance to the image border.

Count, peak height, radius, and spacing are divided by their image medians, so that the score refers to the other cells of the same image. A logistic model on the standardized features and their squares (23 parameters, $\ell_2$ weight 1) is fitted to validation detections, labeled 1 if matched to a reference point and 0 otherwise. Its output, $P(\text{match})$, estimates agreement with the reference annotations; because these may be incomplete, we call a detection without a reference point \emph{unmatched} rather than false. The network is not changed, and no test label is used. $P(\text{match})$ can rank detections for review or, thresholded on validation data, replace the basin filter. Computing the features takes about 0.5~s of CPU time per $1400\times1400$ image.

\section{Experimental Setup}
\textit{Data.} The Retina and Optic Nerve Research Laboratory at Dalhousie University provided existing mouse retinal images acquired under institutional animal care approvals. No new animal procedures were performed as part of this study. Whole-mounted retinas were immunolabeled for RBPMS, a selective RGC marker \cite{rodriguez2014rbpms}, and imaged with a Zeiss Axio Imager M2; each $1400\times1400$ image covers about $318\times318~\mu$m of central, middle, or peripheral retina (Table~\ref{tab:data}). RGC-Approx has naturally displaced clicks made for counting and is evaluated for counting only. RGC-Structured, from different animals and a different operator, has more consistently placed points and an animal-disjoint split (23/5/5 mice). Neither has instance masks. DSB2018 (BBBC038) \cite{caicedo2019nucleus} provides heterogeneous nuclear images.

\begin{table}[t]
\caption{Datasets. Splits are train/validation/test images.}
\label{tab:data}
\centering
\footnotesize
\setlength{\tabcolsep}{3.5pt}
\begin{tabular}{lrrrlc}
\toprule
Dataset & Animals & Images & Cells & Split & Level \\
\midrule
RGC-Approx & 41 & 923 & 313,816 & 737/156/30 & image \\
RGC-Struct. & 33 & 791 & 253,612 & 552/119/120 & animal \\
DSB2018 \cite{caicedo2019nucleus} & -- & 670 & 29,461 & 468/101/101 & image \\
\bottomrule
\end{tabular}
\end{table}

\textit{Training.} RGC images are converted to DIC-like inputs \cite{kagalawa1998computational} with normalized Sobel gradients. GeoCell-V1 was trained on RGC-Approx with $\mathcal{L}_{\mathrm{core}}$ and initialized training on RGC-Structured (7 epochs), followed by 9 refinement epochs with Eq.~(\ref{eq:total}), using AdamW and standard flips, rotations, and intensity augmentation on one RTX 4070 Ti SUPER. The DSB2018 model was trained separately with instance masks defining the supports (\emph{mask-assisted}), with a 10-pixel matching tolerance, $t=3$, and the other pixel constants of Section~\ref{sec:rel} scaled by the same ratio. As counting baselines, U-Net \cite{gharaei2024comparative} and Light-U-Net \cite{gharaei2026hybrid} density models were trained on RGC-Approx; Cellpose 2.0 \cite{pachitariu2022cellpose2} and Cellpose-SAM \cite{pachitariu2025cpsam} were used off-the-shelf with validation-selected settings.

\textit{Metrics.} Counting uses Mean absolute error (MAE), mean absolute percentage error (MAPE), and signed bias. For localization, predicted and reference points are matched one-to-one so as to maximize the number of pairs within the tolerance (25 pixels $\approx$ 5.7~$\mu$m for RGCs), breaking ties by total distance; precision, recall, and F1 are averaged over images. Reliability is evaluated on all unfiltered candidates by the area under the ROC curve (AUROC) and average precision (AP) for detecting \emph{unmatched} detections, by the share of these found when the most doubtful ones are reviewed first (within each image for RGC; pooled for DSB2018, whose images contain few cells), and calibration by the Brier score and the expected calibration error (ECE, 15 equal-width bins). Counting and localization intervals resample animals and then images ($B=10{,}000$); reliability intervals resample test animals for RGC and images for DSB2018 ($B=1000$).

\section{Results}
\subsection{Counting and Localization}
Table~\ref{tab:counting} compares counting errors. On the 30-image RGC-Approx test set, GeoCell-V1 has the lowest overall MAPE (6.63\%, vs.\ 6.80\% for U-Net), a margin small enough to be read as parity; Light-U-Net remains better in the sparse periphery.\footnote{The overall Light-U-Net value was mis-tabulated in \cite{gharaei2025xgbunetfuse}, where its peripheral value (5.48\%) was listed as the overall value; recomputation from the original predictions on the same 30 images gives 7.58\%.} On five unseen mice, GeoCell reaches 6.09\% MAPE (95\% CI 3.68--10.74\%), MAE 15.61 cells, and bias $-0.03$ cells per image, with localization precision 0.886, recall 0.894, and F1 0.888 (0.866--0.904; central, middle, peripheral: 0.908, 0.913, 0.844). Off-the-shelf Cellpose-SAM has 10.00\% MAPE here but is better in the periphery, and one tuning protocol on five animals does not establish a general advantage.

\begin{table}[t]
\caption{Counting MAPE (\%) by retinal region (C/M/P: central/middle/peripheral). Cellpose models were used off-the-shelf.}
\label{tab:counting}
\centering
\footnotesize
\setlength{\tabcolsep}{3.5pt}
\begin{tabular}{lccccc}
\toprule
 & Val & \multicolumn{4}{c}{Held-out test} \\
\cmidrule(lr){2-2}\cmidrule(lr){3-6}
Method & All & C & M & P & All \\
\midrule
\multicolumn{6}{l}{\textit{RGC-Approx (image-level split, 30 test images)}} \\
Light-U-Net \cite{gharaei2026hybrid} & 11.66 & 10.41 & 5.39 & \textbf{5.48} & 7.58 \\
U-Net \cite{gharaei2024comparative} & 10.21 & 7.12 & 4.70 & 9.20 & 6.80 \\
Cellpose 2.0 \cite{pachitariu2022cellpose2} & -- & 18.54 & 18.37 & 12.65 & 17.11 \\
GeoCell-V1 & \textbf{9.91} & \textbf{6.35} & \textbf{4.00} & 10.88 & \textbf{6.63} \\
\midrule
\multicolumn{6}{l}{\textit{RGC-Structured (animal-disjoint, 120 test images, 5 mice)}} \\
Cellpose-SAM \cite{pachitariu2025cpsam} & -- & 14.03 & 10.21 & \textbf{5.75} & 10.00 \\
GeoCell & 4.91 & \textbf{4.32} & \textbf{4.38} & 9.57 & \textbf{6.09} \\
\bottomrule
\end{tabular}
\end{table}

\textit{Decoder.} On validation, the refinement stage lowers MAE from 22.52 to 18.85 cells with a fixed decoder. With the network fixed, a constant 16-pixel basin threshold undercounts heavily (bias $-19.29$) because it removes compact cells in crowded fields; a scale-relative threshold gives MAE 17.89, and the crowding-aware rule of Eq.~(\ref{eq:filter}) gives MAE 13.65 and MAPE 4.91\%. On test, this filter lowers MAPE from 11.18\% to 6.09\% (paired gain 95\% CI 2.90--8.58 points) but removes some matched detections together with unmatched ones (recall $0.941\rightarrow0.894$, F1 $0.906\rightarrow0.888$). This trade-off motivates a better criterion for which candidates to keep.

\subsection{Which Detections Can Be Trusted?}
Table~\ref{tab:auroc} shows how well each score separates unmatched from matched detections; 10.4\% of RGC and 15.8\% of DSB2018 candidates are unmatched. The field-geometry score is the best single-pass score on both. On RGC it exceeds vote-peak height, the confidence a center-map detector would offer, by 0.055 AUROC (95\% CI 0.044--0.069), and peak plus size and spacing by 0.037 (0.031--0.044), and it is ahead in each of the five test mice. On DSB2018 the margins are 0.199 (0.101--0.250) and 0.178 (0.088--0.229).

\begin{table}[t]
\caption{Detecting unmatched detections on the test sets (AUROC with 95\% CI, and average precision).}
\label{tab:auroc}
\centering
\footnotesize
\setlength{\tabcolsep}{3pt}
\begin{tabular}{lcccc}
\toprule
 & \multicolumn{2}{c}{RGC (unseen mice)} & \multicolumn{2}{c}{DSB2018} \\
\cmidrule(lr){2-3}\cmidrule(lr){4-5}
Score & AUROC & AP & AUROC & AP \\
\midrule
Basin size & .579 (.556--.602) & .185 & .683 (.608--.741) & .356 \\
Vote peak & .764 (.743--.794) & .308 & .719 (.670--.786) & .323 \\
Peak+size+spacing & .782 (.763--.806) & .342 & .740 (.692--.802) & .367 \\
TTA (8 passes) & .791 (.775--.818) & .424 & .866 (.824--.895) & .616 \\
\textbf{Field geometry} & \textbf{.818} (.795--.844) & \textbf{.495} & \textbf{.918} (.865--.940) & \textbf{.767} \\
\bottomrule
\end{tabular}
\end{table}

\textit{Test-time augmentation.} A common way to obtain confidence without changing a network is test-time augmentation (TTA). We ran each model on eight flipped and rotated versions of every image, matched the detections of each version one-to-one to the original ones within a radius chosen on validation (25 pixels for RGC, 5 for DSB2018), and fitted the same logistic model to the share of versions that find a cell, the spread of their locations, and their peak heights. On the same detections, one pass with field geometry exceeds this eight-pass score by 0.027 AUROC (95\% CI 0.016--0.040) on RGC, and is ahead in each of the five mice, and by 0.053 (0.022--0.072) on DSB2018. The two sources are partly complementary on RGC, where adding TTA raises AUROC by 0.018 (0.012--0.025) to 0.836, but not on DSB2018 (0.004, CI $-0.001$ to 0.015). On RGC, TTA takes 3.9~s per image for its passes and decoding, against 1.0~s for one pass, decoding, and features (DSB2018: 0.43~s against 0.07~s).

\begin{figure}[t]
\centering
\includegraphics[width=0.9\columnwidth]{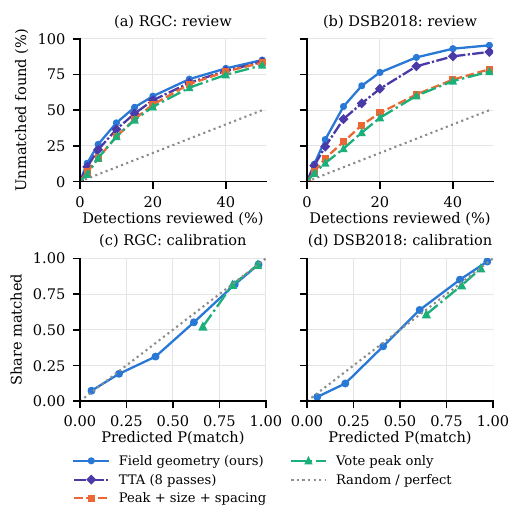}
\caption{Test sets. Top: share of all unmatched detections found when the most doubtful detections are reviewed first. Bottom: share of detections that are matched against the predicted $P(\text{match})$, in bins with edges 0, 0.1, 0.3, 0.5, 0.7, 0.9, and 1. Dotted lines mark random order (top) and perfect calibration (bottom).}
\label{fig:review}
\end{figure}

\textit{Calibration.} $P(\text{match})$ can also be read as a probability (Fig.~\ref{fig:review}(c), (d)). On the RGC test set its ECE is 0.009 and its Brier score 0.070, against 0.082 for a logistic model on peak height alone and 0.093 for a constant equal to the validation match rate; on DSB2018 the ECE is 0.022 and the Brier scores are 0.069, 0.122, and 0.133. The model on peak height alone never predicts below 0.5 on either set, so it cannot mark a detection as more likely wrong than right. Calibration of our score is weaker in the sparsely populated middle range: RGC detections scored 0.3--0.5 average 0.41, but only 0.31 are matched.

\begin{figure*}[t]
\centering
\includegraphics[width=0.9\textwidth]{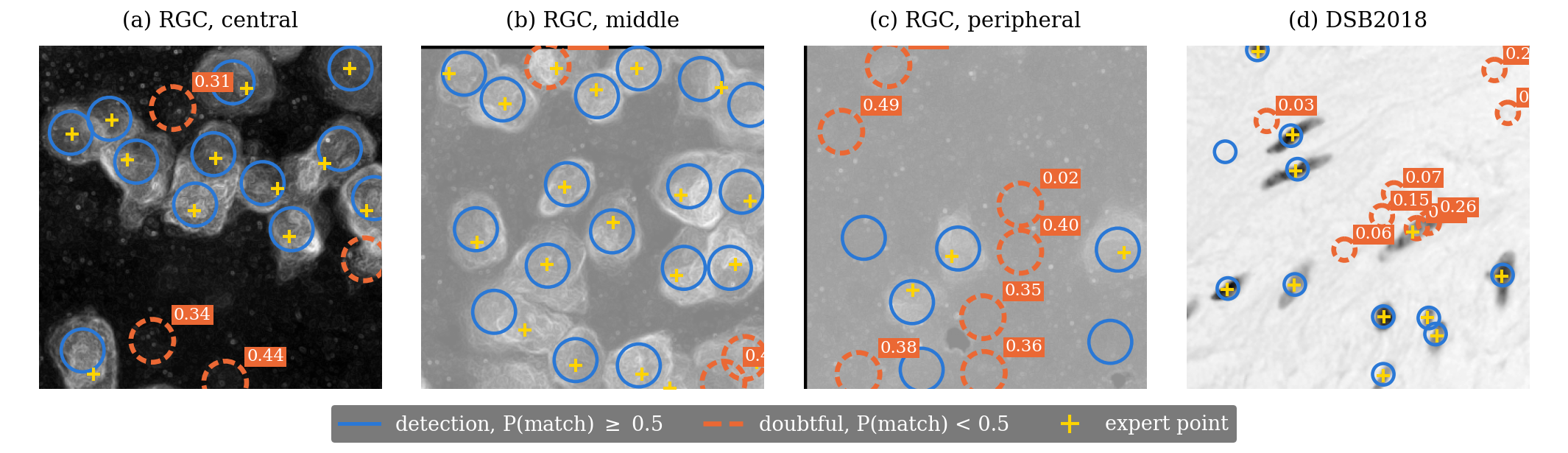}
\caption{Per-cell reliability on test images, chosen as examples with several doubtful detections. All candidates are shown before filtering; numbers are $P(\text{match})$ for those below 0.5.}
\label{fig:cells}
\end{figure*}

\textit{Review effort.} The advantage is largest where a reviewer starts (Fig.~\ref{fig:review}). Among the 2\% most doubtful RGC detections, 72\% are unmatched, compared with 28\% when ranked by peak height and 58\% by TTA, and reviewing 10\% finds 41\% of all unmatched detections (peak: 31\%; TTA: 37\%). On DSB2018, 96\% of the top 2\% are unmatched (peak: 46\%; TTA: 88\%), and reviewing 10\% finds 53\% (peak: 23\%; TTA: 44\%). Fig.~\ref{fig:cells} shows typical doubtful detections: responses on background and between cells, mostly without an expert point, alongside some matched cells that also deserve a look.

\textit{Across the retina.} The AUROC gain over peak height holds in each region (Table~\ref{tab:region}): 0.072 (95\% CI 0.058--0.083) centrally, 0.063 (0.047--0.077) in the middle, and 0.024 (0.011--0.051) peripherally.

\begin{table}[t]
\caption{Detecting unmatched detections within each retinal region (RGC test set, AUROC).}
\label{tab:region}
\centering
\footnotesize
\begin{tabular}{lccc}
\toprule
Region & Unmatched & Vote peak & Field geometry \\
\midrule
Central & 8.7\% & .715 & \textbf{.787} \\
Middle & 7.9\% & .752 & \textbf{.815} \\
Peripheral & 17.6\% & .819 & \textbf{.844} \\
All & 10.4\% & .764 & \textbf{.818} \\
\bottomrule
\end{tabular}
\end{table}

\subsection{Reliability as the Detection Filter}
Table~\ref{tab:filter} replaces the size-based rule with a threshold on $P(\text{match})$ chosen for validation counting error. On the unseen mice, F1 rises from 0.888 to 0.916 (paired gain 2.8 points, 95\% CI 2.2--3.4), with both precision and recall higher, while the observed counting error stays similar (6.12\% against 6.09\%; difference $+0.02$ points, CI $-1.64$ to 2.72) and the bias becomes $-3.6$ cells. The single score thus keeps a similar counting error without the localization loss of the hand-designed filter. Choosing the threshold from leave-one-animal-out validation predictions instead (fitted on four animals, applied to the fifth) changes little (0.600 rather than 0.625; F1 0.916, MAPE 6.23\%). On DSB2018, adding the score (threshold chosen for validation F1) to the foreground gate used by that decoder gives only a small, threshold-dependent gain: MAPE falls by 3.9 points (CI 0.2--9.1) and F1 rises by 0.5 points (0.1--1.0), but with a leave-one-image-out threshold (0.15 rather than 0.25) MAPE is 18.8\% against 20.3\% for the gate alone, and F1 0.863 against 0.861.

\begin{table}[t]
\caption{Filtering with the reliability score (thresholds from validation).}
\label{tab:filter}
\centering
\footnotesize
\setlength{\tabcolsep}{3.5pt}
\begin{tabular}{lccccc}
\toprule
Filter & MAPE & Bias & P & R & F1 \\
\midrule
\multicolumn{6}{l}{\textit{RGC, unseen mice}} \\
None & 11.18 & $+13.6$ & .880 & \textbf{.941} & .906 \\
Basin size, crowding-aware & \textbf{6.09} & $0.0$ & .886 & .894 & .888 \\
$P(\text{match})\ge0.625$ & 6.12 & $-3.6$ & \textbf{.918} & .919 & \textbf{.916} \\
\midrule
\multicolumn{6}{l}{\textit{DSB2018, mask-assisted}} \\
None & 30.8 & $-0.1$ & .852 & \textbf{.840} & .831 \\
Foreground gate & 20.3 & $-2.1$ & .914 & .828 & .861 \\
Gate and $P(\text{match})\ge0.25$ & \textbf{16.4} & $-3.9$ & \textbf{.924} & .824 & \textbf{.866} \\
\bottomrule
\end{tabular}
\end{table}

\subsection{What Carries the Signal?}
Table~\ref{tab:cues} adds one group of cues at a time to vote-peak height. On RGC each geometric group helps and the groups are partly redundant: removing any one of them changes the full model's AUROC by at most 0.012. On DSB2018, convergence or basin shape alone reaches almost the full result, whereas size and spacing add little. The information that peak height and size miss lies mainly in how the vectors converge and how the basin is shaped, which only a vector field provides.

\begin{table}[t]
\caption{AUROC for unmatched detections when one group of cues is added to vote-peak height.}
\label{tab:cues}
\centering
\footnotesize
\begin{tabular}{lcc}
\toprule
Cues & RGC & DSB2018 \\
\midrule
Vote peak only & .764 & .719 \\
\quad + size and spacing & .782 & .740 \\
\quad + convergence & .787 & .904 \\
\quad + basin shape & .792 & .900 \\
\quad + border distance & .786 & .724 \\
All cues (field geometry) & \textbf{.818} & \textbf{.918} \\
\bottomrule
\end{tabular}
\end{table}

\subsection{Robustness and Cost}
The offset field tolerates the choices a user must make. Retraining with supports of $s=15$ or 35 pixels instead of 25, without retuning the decoder, gives test MAPE of 4.35\% and 4.73\%. Varying vote smoothing, peak threshold, minimum peak distance, or merge distance one at a time keeps MAPE within 6.0--9.1\%. Removing the sink or hard-background terms changes MAPE by $+0.33$ and $-0.38$ points. To test sensitivity to click placement, we retrained from GeoCell-V1 after displacing every training and validation click by Gaussian noise with $\sigma=5$ pixels per axis (mean displacement 6.3 pixels, 1.4~$\mu$m): test MAPE is 6.94\% and F1 0.870, compared with 6.09\% and 0.888. Each of these is a single training run. A full image takes $0.63\pm0.06$~s for network, voting, and filtering on the GPU, plus the reliability features.

The same basins also give coarse cell regions: in the DSB2018 model, assigning pixels to their destinations gives object F1 at IoU 0.5 of 0.632 at fixed detections, compared with 0.357 for discs of the median nucleus radius.

\section{Discussion and Limitations}
Per-cell reliability lets an expert start review with a small set in which unmatched detections are concentrated instead of checking a whole field. Several limits apply. Since reference annotations may be incomplete, an unmatched detection is not necessarily a biological false positive; the score estimates agreement with the available annotations and prioritizes detections for expert verification. The score rates detections that exist and cannot point to missed cells. It was fitted on validation data of the same cohort and imaging protocol as the test data, and a new protocol would need its own labeled validation images. The RGC test set has five animals from one laboratory, and the decoder is weakest in sparse peripheral fields. Point-and-scale supervision assumes compact cells of similar size; the DSB2018 model used masks, so point-only training was evaluated on RGCs only. Pixel distances must be rescaled if magnification changes.

\section{Conclusion}

GeoCell derives cell counts, locations, and per-cell reliability estimates from a single geometric offset field learned from approximate point annotations. On five unseen mice, it achieved a counting MAPE of 6.09\% and a localization F1 of 0.888. Replacing the hand-designed detection filter with the reliability score increased F1 to 0.916 at comparable counting accuracy (6.12\% MAPE). On RGC images, the score ranked unmatched detections better than vote-peak height in all three retinal regions and outperformed eight-pass test-time augmentation overall at approximately one-quarter of its runtime. On DSB2018 nuclei, where a separate model was trained with instance masks, the ranking advantage over both baselines was even larger. These findings demonstrate that the geometry used to localize cells can also indicate which detections warrant expert review, without requiring an additional network or repeated inference. The RGC-Structured images and annotations are available on request through Zenodo \cite{gharaei2026rgcdata}. Code is available at \url{https://github.com/envai76/GeoCell-counting}.

\section*{Acknowledgment}
Generative AI tools were used to assist with drafting, language refinement, condensation, and formatting figures and tables based on the authors’ original research and experimental records. All research, experimental design, analyses, interpretations, and conclusions are the authors’ own. The authors take full responsibility for the manuscript’s integrity and originality.

\bibliographystyle{IEEEtran}
\bibliography{refs}

\end{document}